%% file: main.tex
\documentclass[10pt,twocolumn,letterpaper]{article}

\usepackage[pagenumbers]{cvpr} 

\input{preamble}
\definecolor{cvprblue}{rgb}{0.21,0.49,0.74}
\usepackage[pagebackref,breaklinks,colorlinks,allcolors=cvprblue]{hyperref}

\def\confName{CVPR}
\def\confYear{2027}

\title{LesionRG: Quantitative-Aware, Lesion-Grounded 3D Vision-Language Modeling for PSMA PET/CT Report Generation}

\author{Yang Xing$^{1}$ \qquad
Savas Ozdemir$^{2}$ \qquad
Hongxu Jiang$^{1}$ \qquad
Ying Zhang$^{3}$ \qquad
Oge Marques$^{4}$ \\
Chenyu You$^{5}$ \qquad
Yang Lu$^{6}$\qquad
Kang Wang$^{7}$\qquad
Tinsu Pan$^{6}$ \qquad
Yang Yang$^{7}$\qquad
Kuang Gong$^{1}$ \qquad\\[0.5em]
$^{1}$Department of Biomedical Engineering, University of Florida, Gainesville, FL, USA\\
$^{2}$Department of Radiology, University of Florida, Jacksonville, FL, USA \\
$^{3}$Research Computing, University of Florida, Gainesville, FL, USA 
$^{4}$NVIDIA, USA\\
$^{5}$Department of Applied Mathematics \& Statistics,
Stony Brook University, Stony Brook, NY, USA\\
$^{6}$Division of Diagnostic Imaging, The University of Texas MD Anderson Cancer Center, Houston, TX, USA \\
$^{7}$Department of Radiology, UC San Francisco, San Francisco, CA, USA \\
}

\begin{document}
\maketitle
\input{sec/0_abstract}    
\input{sec/1_intro}
\input{sec/2_related_work}
\input{sec/3_method}
\input{sec/4_experiments}

\input{sec/5_discussion}
\input{sec/6_conclusion}

{
    \small
    \bibliographystyle{ieeenat_fullname}
    \bibliography{main}
}

\input{sec/X_suppl}

\end{document}

%% file: sec/0_abstract.tex
\begin{abstract}
Automated PET/CT report generation requires interpreting whole-body scans while accurately characterizing individual lesions and their tracer uptake. Existing vision-language models rely primarily on scan-level representations, making it difficult to identify focal abnormalities and link each uptake measurement to the corresponding lesion. In this paper, we propose LesionRG, a lesion-grounded vision-language framework that augments the scan-level representation with visual features and uptake measurements for individual lesions. We train a dedicated lesion encoder to align local visual features with lesion descriptions via contrastive learning, then embed each lesion’s maximum standardized uptake value (SUVmax) in its visual representation. A hierarchical lesion-set fusion module models relationships among lesions to capture the overall pattern of disease. During post-training, we use clinical evaluation scores as rewards to refine the report generator. Compared with the state-of-the-art baseline on PSMA PET/CT, our framework improves BLEU-1 from 0.3617 to 0.4572, CIDEr from 0.0312 to 0.1189, and clinical macro F1 from 0.323 to 0.791. After adaptation to FDG PET/CT, our framework also outperforms existing report generation methods for this tracer. These results suggest that lesion-level grounding is a promising direction for automated radiology reporting. Code and model weights will be made publicly available.
\end{abstract}

%% file: sec/1_intro.tex
\section{Introduction}
\label{sec:intro}
\begin{figure}[t]
    \centering
    \includegraphics[width=\linewidth]{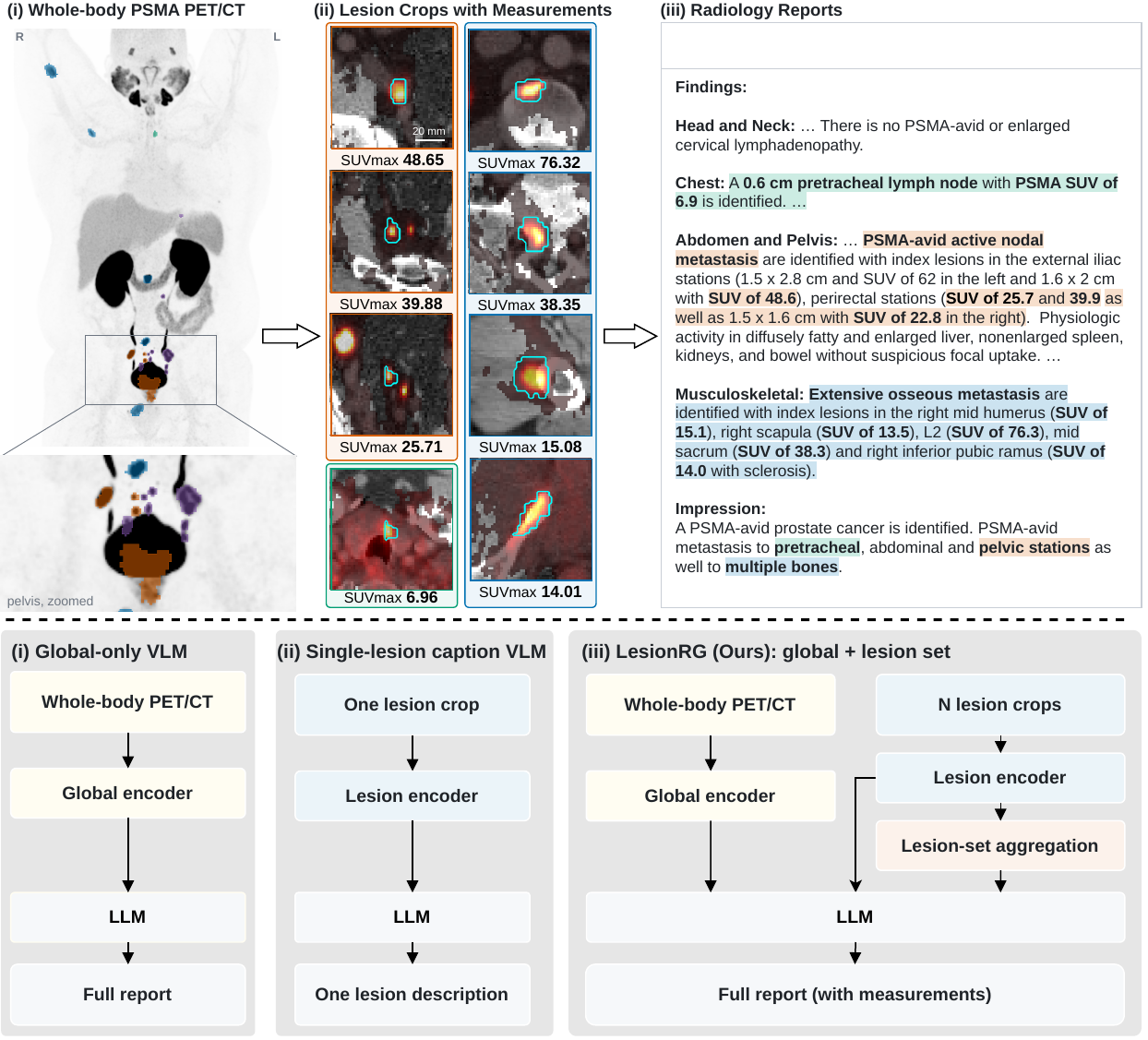}
    \caption{Lesion-grounded PET/CT report generation. Top: A report summarizes collective findings and details representative lesions; colors link lesions in the PET MIP and crops to the matching report text. Bottom: Unlike global-only and single-lesion captioning VLMs, our model combines global context with a lesion set and measured SUVmax to generate the full report.}
    \label{fig:clinical_motivation}
\end{figure}

Positron emission tomography/computed tomography (PET/CT) combines functional and anatomical information for cancer diagnosis and management. In particular, prostate-specific membrane antigen (PSMA) PET/CT supports prostate cancer staging, recurrence detection, and treatment planning~\cite{hofman_prostate-specific_2020, bettermann_68ga-psma-11_2019}. Accurate interpretation of these scans requires detecting and anatomically localizing lesions, quantifying tracer uptake using measures such as maximum standardized uptake value (SUVmax), and assessing whole-body disease distribution~\cite{sartor_lutetium-177psma-617_2021, gafita_novel_2022}, as shown in Fig.~\ref{fig:clinical_motivation}. Synthesizing these findings into comprehensive, clinically accurate reports requires substantial time and specialized expertise, motivating the development of automated report generation methods for 3D PET/CT.

Recent advances in vision-language models (VLMs) have enabled automated radiology report generation by integrating visual representations with large language models (LLMs)~\cite{liu2023llava,li2023llavamed}. Although substantial progress has been made with 2D X-ray and 3D medical images, whole-body PET/CT presents additional challenges because it requires jointly interpreting tracer uptake, anatomical structures, and lesion-specific quantitative measurements. Recent frameworks, including PETRG-3D and PETAR, have advanced PET/CT report generation. Nevertheless, integrating fine-grained lesion evidence with global disease context to produce clinically faithful reports remains challenging.

A central challenge is preserving lesion-specific information while modeling whole-body disease patterns. Existing VLMs often compress whole-volume visual features into a limited number of tokens, which may obscure small lesions and quantitative details critical to PET interpretation. Explicit lesion encoding can preserve local evidence, but its computational cost increases with lesion count. Moreover, independent lesion representations do not explicitly capture relationships across disease sites, whereas excessive aggregation may obscure clinically meaningful differences among lesions. Beyond visual representation, conventional supervised training optimizes token-level likelihood rather than clinical correctness, potentially producing reports that omit important findings or misrepresent disease distribution. These challenges motivate a unified framework that preserves lesion-level evidence, efficiently summarizes variable-sized lesion sets, and optimizes for clinical agreement.

To address these challenges, we propose LesionRG, a lesion-grounded VLM framework for automated 3D PET/CT report generation (RG) that integrates global imaging context, quantitative lesion representations, and clinically aligned optimization. Specifically, a dedicated 3D lesion encoder extracts localized visual features from individual PET/CT lesions, which are associated with explicitly measured SUVmax values to preserve quantitative evidence. We further introduce a hierarchical lesion-fusion module that efficiently models inter-lesion relationships and aggregates lesion sets of varying sizes into compact summary tokens while retaining the original lesion representations for detailed reporting. Finally, we use reinforcement learning post-training with complementary clinical rewards based on PSMA-adapted RaTEScore and RadGraph to encourage clinically consistent descriptions of disease findings and their anatomical relationships.

We evaluate our framework on a PSMA PET/CT dataset using conventional language-generation metrics and clinical evaluation measures. Ablation studies assess the contributions of lesion encoding, lesion-set aggregation, and clinical reward-based post-training, while comparisons using expert-provided and automatically segmented lesion masks examine robustness to segmentation quality. We further evaluate cross-tracer adaptability on an external FDG PET/CT dataset derived from AutoPET, demonstrating competitive performance against existing FDG report generation methods after limited additional fine-tuning. Our main contributions are summarized as follows:
\begin{itemize}
    \item \textbf{Quantitative lesion-grounded representation.}
    We introduce a dedicated 3D lesion encoding framework that associates localized PET/CT visual features with explicit SUVmax measurements, enabling fine-grained lesion characterization in 3D report generation.

    \item \textbf{Hierarchical lesion-set aggregation.}
    We develop a hierarchical lesion-set fusion mechanism to model inter-lesion relationships and summarize variable-sized lesion sets while preserving individual lesion representations for detailed reporting.

    \item \textbf{Clinically aligned report generation.}
    We incorporate reinforcement learning post-training with complementary clinical rewards to improve report faithfulness, and validate the framework through comprehensive PSMA PET/CT and external FDG PET/CT evaluations.
\end{itemize}

%% file: sec/2_related_work.tex
\section{Related Work}
\label{sec:related_work}

\subsection{3D Medical VLMs for Report Generation}

Recent advances in medical VLMs have extended automated radiology report generation from 2D to 3D. CT2Rep~\cite{ct2rep2024} introduced an autoregressive framework for generating reports from 3D CT volumes, while M3D~\cite{bai2024m3d} and RadFM~\cite{wu2025radfm} developed general-purpose multimodal representations for diverse 3D medical imaging tasks. CT-CLIP and CT-CHAT~\cite{hamamci2026ctrate} further demonstrated the effectiveness of 3D image-text alignment and language model integration for CT interpretation. Collectively, these approaches established the foundations for 3D medical language understanding and generation.

More recently, PET/CT-specific models have addressed the additional complexity of combining functional and anatomical information. PET2Rep~\cite{zhang2026pet2rep} explored automated PET report generation, while PETRG-3D~\cite{jiao2025petrg} introduced dual-branch PET/CT encoding with style-adaptive prompting for 3D PET/CT interpretation. RIDE~\cite{wang2026ride} incorporated TNM-oriented structured impressions and organ-wise exemplar retrieval for clinically accountable FDG PET/CT reporting. Xing et al.~\cite{xing2026unifiedvisionlanguagemodelpsma} developed a unified VLM for PSMA PET/CT report generation, visual question answering, and lesion segmentation, which we refer to as UniPSMA. These developments demonstrate the importance of modality-specific modeling and structured clinical evidence. However, faithfully translating the heterogeneous characteristics of multiple spatially distributed lesions into a coherent whole-body report remains a central challenge.

\subsection{Anatomical and Lesion-Grounded Generation}

Fine-grained visual grounding has emerged as an important direction for improving the clinical specificity of generated reports. RadGenome-Chest CT~\cite{zhang2025radgenome} established region-level associations between anatomical masks and radiological descriptions. Building on localized representations, Reg2RG~\cite{chen2025reg2rg} integrated segmentation-guided regional features with global CT context, while AutoRG-Brain~\cite{lei2026autorg} combined abnormality segmentation and visual prompting for grounded brain MRI reporting. CT-GRAPH~\cite{kalisch2025ctgraph} modeled hierarchical anatomical relationships through graph attention, and MedRegion-CT~\cite{kyung2025medregionct} incorporated mask-guided features and quantitative anatomical attributes into CT report generation.

In PET/CT imaging, location-guided lesion captioning~\cite{yu2025lesioncaption} leveraged anatomical localization to generate lesion-specific descriptions, while PETAR~\cite{maqbool2025petar} introduced mask-aware volumetric representations for localized findings generation. More closely related to whole-body reporting, Yu et al.~\cite{yu2026semantically} employed Set Transformer-based lesion aggregation and semantic alignment to associate multiple lesions with report descriptions. HiRRA~\cite{nguyen2026hirra} further modeled relationships among PET/CT regions of interest through graph-based reasoning. These studies establish the value of localized evidence and inter-region modeling. Motivated by these advances, our framework combines contrastively aligned lesion representations with hierarchical lesion-set fusion, preserving individual lesion characteristics and quantitative attributes while capturing collective disease patterns for whole-body report generation.

\subsection{Clinical Reward-Based Optimization}

Conventional report generation objectives primarily optimize correspondence with reference text, which does not necessarily ensure clinical factual consistency. To address this limitation, RadGraph~\cite{jain2021radgraph} introduced structured extraction of radiological entities and relations, while RaTEScore~\cite{zhao2024ratescore} proposed entity-aware semantic evaluation sensitive to clinical terminology and negation. These developments provide complementary measures of clinical correctness beyond lexical similarity.

Clinical evaluation measures have also been incorporated into training objectives for report generation. Delbrouck et al.~\cite{delbrouck2022semantic} introduced RadGraph-based semantic rewards to improve factual completeness and correctness. More recently, EditGRPO~\cite{zhang2025editgrpo} employed reinforcement learning with corrective edits, while ESC-RL~\cite{zhou2026escrl} introduced evidence-aware rewards and self-correcting preference learning to improve clinical faithfulness. AVP2CD~\cite{zuo2026avp2cd} combined anatomical grounding with clinical-semantic rewards for MRI report generation. Following this direction, we incorporate RaTEScore- and RadGraph-based rewards, both fine-tuned on PSMA PET/CT data, into report generation post-training, complementing lesion-grounded visual representations with optimization for clinical consistency.

%% file: sec/3_method.tex
\section{Method}
\label{sec:method_overview}
\begin{figure*}[t]
    \centering
    \includegraphics[width=0.8\textwidth]{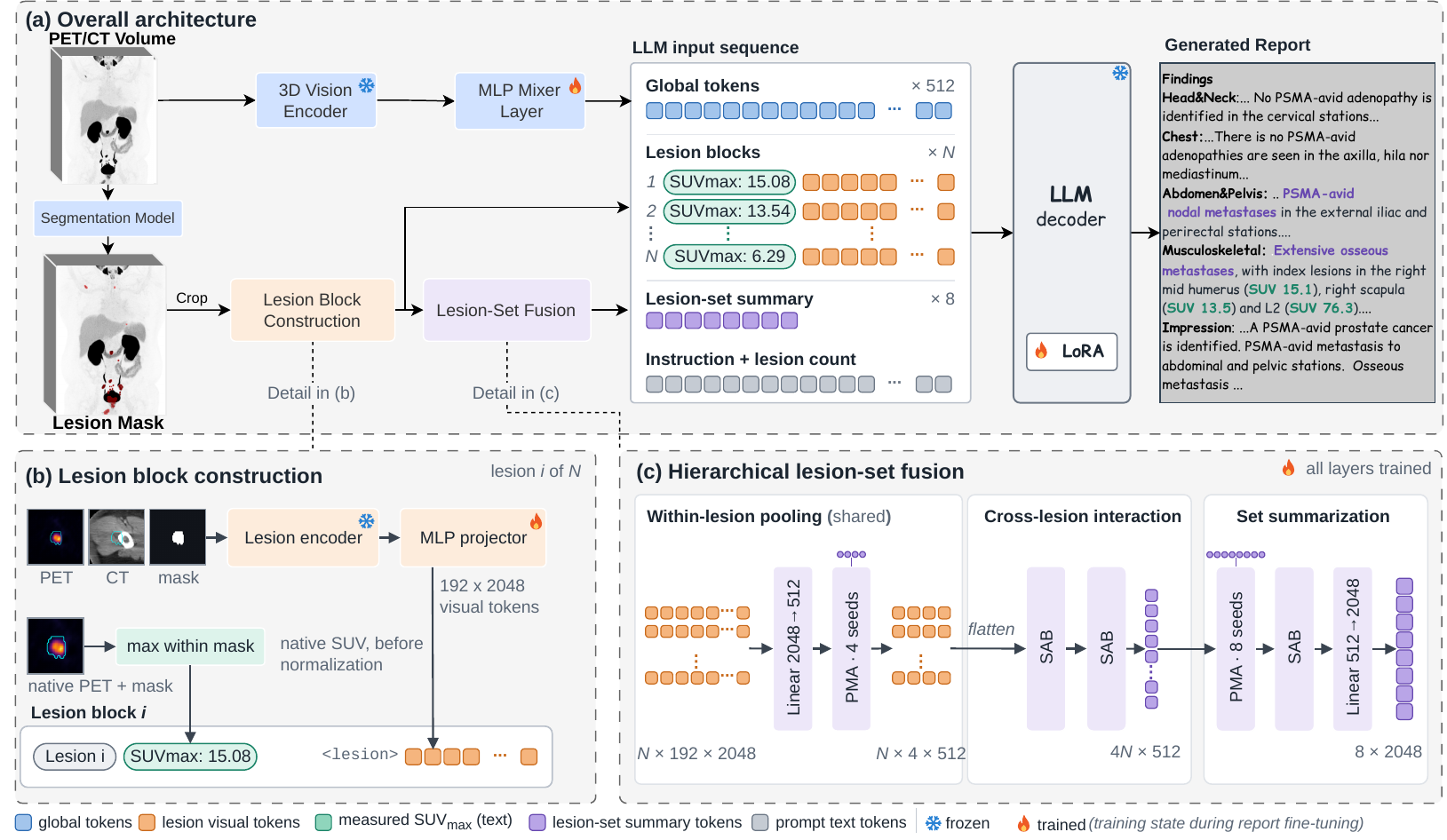}
    \caption{Framework overview. (a) Report is generated conditioned on global tokens, $N$ lesion blocks, lesion-set summary tokens, and the instruction; lesion masks come from a pretrained nnUNet. (b) Each lesion block pairs 192 visual tokens from a lesion encoder with SUVmax measured on native PET and given as text. (c) Lesion-set fusion: per-lesion PMA pooling, two SABs across lesions, and PMA to eight summary tokens. Snowflake/flame: frozen/trained during report fine-tuning.}
    \label{fig:architecture}
\end{figure*}
The proposed lesion-grounded PET VLM integrates whole-volume context, lesion-specific visual representations, and explicit quantitative measurements (Fig.~\ref{fig:architecture}). It comprises a global vision branch, a lesion-centric branch, and an LLM decoder. Given a paired PET/CT volume, a fixed, pretrained nnUNet-based segmentation model~\cite{isensee2021nnunet} generates lesion masks, from which individual lesion instances are identified. The global branch encodes whole-body anatomical information, while the lesion-centric branch encodes lesion-centered PET/CT crops with target masks and  pairs the resulting visual features with measured SUVmax values. Within the lesion-centric branch, hierarchical lesion-set fusion models interactions among lesion visual features and generates summary tokens that capture collective disease patterns while retaining individual lesion blocks. The LLM generates the report conditioned on the global tokens, individual lesion blocks, lesion-set summary tokens, and reporting instructions. Training proceeds through global and lesion-level image-text alignment, supervised report generation, and clinical reward-based post-training.

\subsection{Lesion Representation and Grounding}
\label{sec:lesion_representation}
\label{sec:quantitative_grounding}
Whole-volume visual representations provide global anatomical information but can overlook fine-grained lesion characteristics. We therefore construct lesion blocks that combine localized visual representations learned through lesion-language alignment with measured SUVmax values, providing lesion-specific visual and quantitative evidence (Fig.~\ref{fig:architecture}(b)).

\noindent\textbf{Lesion-centric visual encoding.} Given a 3D PET/CT volume $X$ and its predicted lesion mask $M$, we apply 3D connected-component analysis to obtain instance masks $\{M_i\}_{i=1}^{N}$, where $N$ denotes the number of detected lesion instances. For each instance, we extract a lesion-centered PET/CT sub-volume with surrounding anatomical context. The corresponding cropped instance mask distinguishes the target lesion from surrounding structures and other lesions within the crop. A shared 3D lesion encoder processes each PET/CT crop with its target mask. A learnable MLP projector maps the encoded features of lesion $i$ into visual tokens $\mathbf{V}_i \in \mathbb{R}^{T_\ell \times d}$, where $T_\ell=192$ and $d=2048$.

\noindent\textbf{Lesion-language contrastive alignment.} To establish correspondence between localized imaging evidence and clinical descriptions, we train the lesion encoder using lesion-centered PET/CT crops and target masks paired with corresponding lesion descriptions, following the pairing procedure described in the experiment setup (Sec.~\ref{sec:exp_setup}). Following the CLIP~\cite{radford2021clip} paradigm, the lesion encoder and a text encoder independently map each paired sample into a shared embedding space. Given a batch of $B$ lesion-text pairs, we obtain L2-normalized lesion embeddings $z_i$ and text embeddings $t_i$. Their pairwise similarity is defined as
\begin{equation}
s_{ij}=\frac{z_i^\top t_j}{\tau},
\label{eq:lesion_similarity}
\end{equation}
where $\tau$ is a temperature parameter. We train the lesion encoder using a symmetric image-text contrastive objective,
\begin{equation}
\resizebox{0.88\columnwidth}{!}{$\displaystyle
\mathcal{L}_{\mathrm{lesion}}
= -\frac{1}{2B}\sum_{i=1}^{B}
\left[
\log\frac{\exp(s_{ii})}{\sum_{j=1}^{B}\exp(s_{ij})}
+
\log\frac{\exp(s_{ii})}{\sum_{j=1}^{B}\exp(s_{ji})}
\right].
$}
\label{eq:lesion_contrastive}
\end{equation}
This objective aligns matched lesion–description pairs and separates mismatched pairs within each batch. Through lesion-level alignment, the encoder learns localized visual features associated with anatomical location, uptake values, and lesion appearance. The aligned lesion encoder provides the visual features to construct \(\mathbf{V}_i\) for report generation.


\noindent\textbf{Measurement-embedded lesion representations.} 
To provide explicit quantitative evidence alongside the learned visual features, we measure SUVmax directly from the native PET volume in SUV units, denoted by $X_{\mathrm{PET}}^{\mathrm{SUV}}$, before neural-network input normalization. We then serialize each lesion’s identifier and measured \(\mathrm{SUV}_{\max}\) as text. Specifically, $q_i=\operatorname{Serialize}(i,\mathrm{SUVmax}_i)$ denotes the resulting text sequence. We concatenate the embedded text with the corresponding visual tokens to construct the lesion block:
\begin{equation}
    \mathbf{B}_i
    =
    \left[
        \operatorname{Embed}(q_i);
        \mathbf{V}_i
    \right],
    \label{eq:lesion_block}
\end{equation}
where  $\operatorname{Embed}(\cdot)$ denotes the LLM token embedding function and $[\cdot;\cdot]$ denotes sequence concatenation.
Each lesion block preserves the association between a lesion’s visual features and its SUVmax measures. This design reduces reliance on implicit numerical estimation from compressed visual features and makes lesion-specific measurements directly available to the report decoder. The complete lesion blocks $\mathbf{B}_i$ are supplied to the report decoder, while $\mathbf{V}_i$ further serve as inputs to hierarchical lesion-set fusion.

\subsection{Hierarchical Lesion-set Fusion}
\label{sec:lesion_aggregation}

Radiology reports describe both collective findings across lesions and detailed characteristics of representative lesions. To model relationships among independently encoded lesions, we introduce hierarchical lesion-set fusion based on Set Transformer~\cite{pmlr-v97-lee19d}. The module compresses each lesion’s visual tokens, models interactions across lesions, and aggregates the resulting features into a fixed number of summary tokens. The summary tokens complement individual lesion blocks, providing the report decoder with both lesion-specific evidence and context aggregated across lesions.

\noindent \textbf{Within-lesion compression.}
For each lesion $i$, we use the projected visual tokens $\mathbf{V}_i \in \mathbb{R}^{T_\ell \times d}$ defined in Sec.~\ref{sec:lesion_representation}. A shared linear projection reduces the feature dimension $d$ to
$h=512$ and pooling by multihead attention (PMA)~\cite{pmlr-v97-lee19d} compresses the token sequence to $P$ tokens:
\begin{equation}
    \mathbf{A}_i =
    \operatorname{PMA}_{P}\!\left(
        \operatorname{Linear}_{d \rightarrow h}(\mathbf{V}_i)
    \right)
    \in \mathbb{R}^{P \times h}.
    \label{eq:within_lesion_pooling}
\end{equation}
Here, $\operatorname{PMA}_{P}$ uses $P=4$ learnable seed vectors to aggregate each lesion's visual tokens. This compression reduces the sequence length for cross-lesion attention, while retaining multiple pooled tokens per lesion.

\noindent\textbf{Cross-lesion interaction and set summarization.}
We concatenate the compressed representations of all lesions along the token dimension:
\begin{equation}
    \mathbf{A}
    =
    [\mathbf{A}_1;\ldots;\mathbf{A}_N]
    \in \mathbb{R}^{NP \times h}.
\end{equation}
Two set attention blocks (SABs)~\cite{pmlr-v97-lee19d} jointly process the concatenated tokens to model relationships across lesions:
\begin{equation}
    \mathbf{Z}
    =
    \operatorname{SAB}_{2}\!\left(
        \operatorname{SAB}_{1}(\mathbf{A})
    \right)
    \in \mathbb{R}^{NP \times h}.
    \label{eq:cross_lesion_attention}
\end{equation}
Each SAB comprises multihead self-attention and a token-wise feed-forward network with residual connections and layer normalization. A second PMA module uses $T_s=8$ learnable seed vectors to aggregate the contextualized tokens into eight lesion-set summary tokens. An additional SAB models interactions among these summaries, and a projection layer maps them to LLM embedding dimension:
\begin{equation}
    \mathbf{S}
    =
    \operatorname{Linear}_{h \rightarrow d}\!\left(
        \operatorname{SAB}_{3}\!\left(
            \operatorname{PMA}_{T_s}(\mathbf{Z})
        \right)
    \right)
    \in \mathbb{R}^{T_s \times d}.
    \label{eq:lesion_set_summary}
\end{equation}
With shared within-lesion pooling and no lesion-order embeddings, the SAB–PMA aggregation produces summary tokens that are invariant to lesion ordering.

\subsection{Global-Local Fusion and Report Generation}
\label{sec:global_local_fusion}

We integrate whole-volume context, individual lesion evidence, and lesion-set summaries through a unified multimodal sequence. A pretrained global vision encoder extracts features from the whole-body PET/CT volume $X$, and a learnable MLP-Mixer projector maps these features to 512 global tokens $\mathbf{G}\in\mathbb{R}^{512\times d}$ in the LLM embedding space. Each lesion is represented by the measurement-embedded block $\mathbf{B}_i$ defined in Eq.~\eqref{eq:lesion_block}. The lesion-set summary tokens $\mathbf{S}$ aggregate information across lesion visual representations (Sec.~\ref{sec:lesion_aggregation}). We concatenate these representations with the embedded reporting instruction to form the decoder input:
\begin{equation}
    \mathbf{H}
    =
    \left[
        \mathbf{G};
        \mathbf{B}_1;\ldots;\mathbf{B}_N;
        \mathbf{S};
        \operatorname{Embed}(\mathcal{I})
    \right],
    \label{eq:multimodal_input}
\end{equation}
where $\mathcal{I}$ contains the reporting instruction and the lesion count $N$. When $N=0$, report generation is conditioned on the global tokens and the reporting instruction only. LLM generates the report by attending to the multimodal input $\mathbf{H}$ and previously generated report tokens. For a target report $Y=(y_1,\ldots,y_T)$, the conditional distribution is
\begin{equation}
    p_{\theta}(Y\mid\mathbf{H})
    =
    \prod_{t=1}^{T}
    p_{\theta}(y_t\mid y_{<t},\mathbf{H}).
\label{eq:report_probability}
\end{equation}
The supervised training objective and subsequent clinical reward-based post-training are described in Sec.~\ref{sec:clinical_post_training}.

\subsection{Training and Reward-Based Post-Training}
\label{sec:clinical_post_training}

\noindent\textbf{Representation alignment.}
We initialize the global vision encoder from a checkpoint pretrained through contrastive learning on paired whole-body PET/CT volumes and radiology reports. We initialize the lesion encoder from M3D-CLIP~\cite{bai2024m3d} and
optimize it using the lesion-language contrastive objective $\mathcal{L}_{\mathrm{lesion}}$ defined in Sec.~\ref{sec:lesion_representation}.

\noindent\textbf{Supervised report generation.}
After representation alignment, we fine-tune the report model by minimizing the autoregressive negative log-likelihood of reference reports given the multimodal input $\mathbf{H}$ (Sec.~\ref{sec:global_local_fusion}). We update the visual projectors, lesion-set fusion module, and decoder adapters while keeping both vision encoders and the base LLM parameters fixed.

\noindent\textbf{Clinical reward-based post-training.}
Clinical reward-based post-training complements token-level supervision by directly optimizing report-level agreement on clinical findings. Starting from the supervised checkpoint, we apply Dr. GRPO~\cite{liu2025Understanding} with a composite clinical reward. For each scan, we sample a group of candidate reports from the rollout policy conditioned on $\mathbf{H}$. We compute each candidate report’s reward against the corresponding reference report using two complementary clinical scores. PSMA-RaTEScore adapts RaTEScore~\cite{zhao2024ratescore} to measure polarity-aware semantic agreement between clinical entities extracted from the generated and reference reports using a PSMA-specific extractor. Using the same extracted entities, we compute a compartment-level F1 score similar to RadGraph-F1~\cite{jain2021radgraph}. Both scores are rescaled to \([0,1]\), and their equally weighted mean serves as the report-level reward. Undefined compartment scores are set to zero, and empty or repetitive reports receive zero total reward. Each candidate’s group-relative advantage is computed as its reward minus the group mean and applied to all tokens in the report. During post-training, we update only the decoder LoRA adapters using a clipped policy objective with constant token-loss normalization and KL regularization against the frozen supervised reference policy.

%% file: sec/4_experiments.tex
\section{Experiments}

\subsection{Experimental Setup}
\label{sec:exp_setup}

\begin{table}[t]
    \centering
    \caption{NLP metrics for PSMA PET/CT report generation on the test set. Best in bold.}
    \label{tab:lesion_repr_nlp}
    \resizebox{\columnwidth}{!}{%
    \begin{tabular}{lccccc}
        \toprule
        Model & BLEU-1 & METEOR & CIDEr & ROUGE-L & BERTScore \\
        \midrule
        PET2Rep
        & 0.2739 & 0.1698 & 0.0052 & 0.1672 & 0.8419 \\
        UniPSMA
        & 0.3617 & 0.1962 & 0.0312 & 0.2342 & 0.8612 \\
        LesionRG (ours)
        & \textbf{0.4572} & \textbf{0.1976} & \textbf{0.1189}
        & \textbf{0.3428} & \textbf{0.8819} \\
        \bottomrule
    \end{tabular}%
    }
\end{table}

\begin{table*}[t]
    \centering
    \caption{Clinical efficacy for PSMA PET/CT report generation on the test set, from patient-level labels in four categories. Best in bold.}
    \label{tab:lesion_repr_ce}
   \scriptsize
    \setlength{\tabcolsep}{3pt}
    \renewcommand{\arraystretch}{1.15}
    \resizebox{\textwidth}{!}{%
    \begin{tabular}{l*{17}{c}}
        \toprule
        & \multicolumn{4}{c}{Primary}
        & \multicolumn{4}{c}{Lymph Node}
        & \multicolumn{4}{c}{Bone Metastasis}
        & \multicolumn{4}{c}{Negative}
        & Average \\
        \cmidrule(lr){2-5}
        \cmidrule(lr){6-9}
        \cmidrule(lr){10-13}
        \cmidrule(lr){14-17}
        \cmidrule(lr){18-18}
        Methods
        & Precision & Recall & F1 & Acc
        & Precision & Recall & F1 & Acc
        & Precision & Recall & F1 & Acc
        & Precision & Recall & F1 & Acc
        & Macro F1 \\
        \midrule
        PET2Rep
        & 0.600 & 0.008 & 0.016 & 0.665
        & 0.344 & \textbf{0.987} & 0.510 & 0.349
        & 0.316 & \textbf{0.974} & 0.477 & 0.323
        & 0.222 & 0.008 & 0.016 & 0.769
        & 0.255 \\
        UniPSMA
        & 0.347 & 0.360 & 0.353 & 0.556
        & 0.396 & 0.309 & 0.347 & 0.602
        & 0.353 & 0.297 & 0.322 & 0.602
        & 0.244 & 0.297 & 0.268 & 0.633
        & 0.323 \\
        LesionRG (ours)
        & \textbf{0.761} & \textbf{0.918} & \textbf{0.832} & \textbf{0.875}
        & \textbf{0.771} & 0.777 & \textbf{0.774} & \textbf{0.844}
        & \textbf{0.829} & 0.863 & \textbf{0.845} & \textbf{0.900}
        & \textbf{0.720} & \textbf{0.705} & \textbf{0.712} & \textbf{0.872}
        & \textbf{0.791} \\
        \bottomrule
    \end{tabular}%
    }
\end{table*}

\noindent\textbf{PSMA PET/CT dataset and report supervision.}
We evaluate our framework on an IRB-approved institutional PSMA PET/CT cohort containing 5,416 reports. 4,139/195/1,082 cases are assigned to training/validation/testing, respectively. All splits are assigned at the case level, and the lesion datasets are also aligned to the report splits to prevent test-case overlap with lesion representation training.

\noindent\textbf{Lesion-level supervision.} 
Lesion instances are derived from masks predicted by an nnUNet-based segmentation model, which is trained using 1,292 human-labeled cases from training split. We identify individual instances from the supplied masks and compute native-image attributes, including SUVmax, voxel volume, centroid, and bounding-box geometry. To obtain lesion-text pairs, we extract lesion descriptions from the preprocessed reports and conservatively associate them with mask instances using reported SUV,
physically mapped slice information, laterality checks, and one-to-one matching. The matching pipeline produces 10,256 lesion-description pairs: 7,871 for training, 360 for validation, and 2,025 for testing, following the existing case-level split.


\begin{table}[t]
    \centering
    \caption{Report generation on AutoPET-RG-Lym after fine-tuning the PSMA-pretrained model. PET-All and PET-Abn are in \%. Best in bold.}
    \label{tab:fdg_transfer}
    \resizebox{\columnwidth}{!}{%
    \begin{tabular}{lccccccc}
        \toprule
        Model & BLEU-4 & METEOR & CIDEr & ROUGE-L
        & BERTScore & PET-all & PET-abn \\
        \midrule
        PET2Rep
        & 0.274 & 0.131 & 0.0007 & 0.170
        & 0.812 & 26.04 & 11.02 \\
        PETRG-3D
        & 0.319 & 0.268 & 0.0024 & 0.379
        & 0.874 & 33.42 & 23.19 \\
        LesionRG (ours)
        & \textbf{0.325} & \textbf{0.325} & \textbf{0.0178}
        & \textbf{0.545} & \textbf{0.918}
        & \textbf{42.03} & \textbf{31.72} \\
        \bottomrule
    \end{tabular}%
    }
\end{table}
\noindent\textbf{Image processing and model configuration.}
The global branch receives two-channel PET/CT volumes of size $2\times400\times256\times256$. The lesion branch receives $3\times32\times128\times128$ crops containing PET, CT, and a binary mask of the target instance. CT is clipped to $[-1000,1000]$ HU and mapped to $[0,1]$, whereas PET is clipped to $[0,50]$ SUV and divided by 50. Each case contains up to 50 supplied lesion crops; lesions beyond this limit are sampled randomly. Cases without supplied lesions remain in the evaluation and use the global branch alone. We use the pretrained M3D-CLIP~\cite{bai2024m3d} vision encoder for lesion representation learning and a frozen pretrained CTViT~\cite{hamamci2026ctrate} encoder for global PET/CT feature extraction. The report decoder is Qwen2.5-3B-Instruct, initialized from InternVL2.5-4B, with low-rank adaptation. Our default set-fusion module compresses each lesion into $P=4$ intermediate tokens and generates $T_s=8$ additional lesion-set summary tokens. The maximum input context is 16,384 tokens, with 2,048 tokens reserved for report generation. Training details are shown in Supplementary Material Sec.~\ref{sec:exp_training}.

\noindent\textbf{Evaluation metrics.}
We evaluate report-generation quality using standard NLP metrics, including BLEU~\cite{papineni_bleu_2001}, METEOR~\cite{satanjeevsatanjeev_banerjee_meteor_2005}, CIDEr~\cite{vedantam_cider_2015}, ROUGE-L~\cite{lin_rouge_nodate}, and BERTScore~\cite{zhang_bertscore_2020}. To assess clinical efficacy, we adapt the structured clinical evaluation protocol of PETRG-3D~\cite{jiao2025petrg} to PSMA imaging. Specifically, an LLM-based extraction pipeline converts generated and reference reports into patient-level binary labels for four clinically relevant categories: primary tumors, lymph node metastases, bone metastases, and negative findings. We compute precision, recall, F1, and accuracy for each category, and report the macro-averaged F1 across all four categories as the overall clinical efficacy score. For FDG PET/CT, we adopt the PETRG-3D clinical metrics: PET-All and PET-Abnormal, which measure agreement across all PET uptake categories and abnormal uptake categories, respectively.

\begin{figure*}[t]
    \centering
    \includegraphics[width=0.85\textwidth]{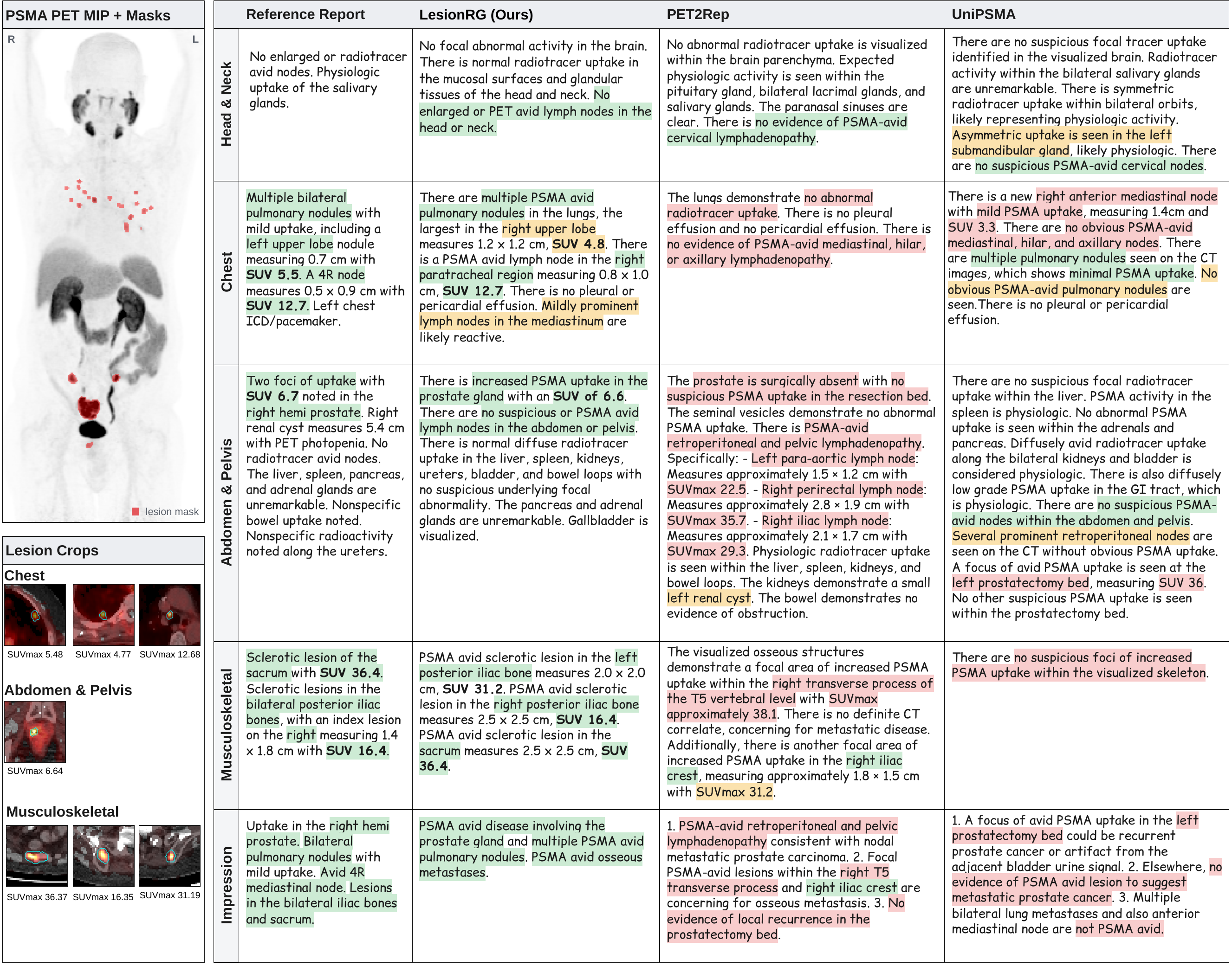}
    \caption{Qualitative comparison on a PSMA PET/CT test case. Left: PET MIP with lesion masks (red) and selected lesion crops with measured $\mathrm{SUV}_{\max}$. Right: Reference and generated reports by region. Green: concordant; yellow: additional or discrepant; red: major discrepancy.}
    \label{fig:qualitative_results}
\end{figure*}
\subsection{PSMA Report Generation Performance}
\label{sec:exp_main}

\noindent\textbf{Report-generation performance.}
We compare the proposed LesionRG against PET2Rep~\cite{zhang2026pet2rep} and UniPSMA~\cite{xing2026unifiedvisionlanguagemodelpsma} on the PSMA PET/CT test set. As shown in Table~\ref{tab:lesion_repr_nlp}, LesionRG achieves the best performance across all five NLP metrics. Compared with UniPSMA, LesionRG improves BLEU-1 from 0.3617 to 0.4572, CIDEr from 0.0312 to 0.1189, and ROUGE-L from 0.2342 to 0.3428. Improvements are also observed in BERTScore (0.8612 to 0.8819), while METEOR shows a smaller gain (0.1962 to 0.1976). These results demonstrate improved agreement with reference reports at both the lexical and semantic levels.

\begin{table}[t]
    \centering
    \caption{Component ablation on the PSMA PET/CT test set. Each row adds one component to the row above. Best in bold.}
    \label{tab:ablation}
    \setlength{\tabcolsep}{5pt}
    \resizebox{\columnwidth}{!}{%
    \begin{tabular}{lcccccc}
        \toprule
        Model Configuration
        & BLEU-1 & METEOR & CIDEr & ROUGE-L & BERTScore & Macro F1 \\
        \midrule
        Global only
        & 0.4125 & 0.1754 & 0.0270 & 0.2613 & 0.8601 & 0.3175 \\
        + Lesion branch
        & 0.4204 & 0.1840 & 0.0860 & 0.3318 & 0.8793 & 0.7718 \\
        + Lesion-set fusion
        & 0.4358 & 0.1875 & 0.0758 & 0.3335 & 0.8800 & 0.7850 \\
        + Clinical reward post-training
        & \textbf{0.4572} & \textbf{0.1976} & \textbf{0.1189}
        & \textbf{0.3428} & \textbf{0.8819} & \textbf{0.7907} \\
        \bottomrule
    \end{tabular}%
    }
\end{table}
\begin{table*}[t]
    \centering
    \caption{Clinical efficacy with nnUNet-predicted versus expert-annotated lesion masks on 294 PSMA PET/CT test cases; the report model is unchanged. Best in bold.}
    \label{tab:mask_source}
    \scriptsize
    \setlength{\tabcolsep}{3pt}
    \renewcommand{\arraystretch}{1.15}
    \resizebox{\textwidth}{!}{%
    \begin{tabular}{l*{17}{c}}
        \toprule
        & \multicolumn{4}{c}{Primary}
        & \multicolumn{4}{c}{Lymph Node}
        & \multicolumn{4}{c}{Bone Metastasis}
        & \multicolumn{4}{c}{Negative}
        & Average \\
        \cmidrule(lr){2-5}
        \cmidrule(lr){6-9}
        \cmidrule(lr){10-13}
        \cmidrule(lr){14-17}
        \cmidrule(lr){18-18}
        Mask source
        & Precision & Recall & F1 & Acc
        & Precision & Recall & F1 & Acc
        & Precision & Recall & F1 & Acc
        & Precision & Recall & F1 & Acc
        & Macro F1 \\
        \midrule
        Auto\_mask
        & 0.571 & 0.800 & 0.667 & 0.864
        & 0.805 & 0.595 & 0.684 & 0.793
        & 0.922 & 0.843 & 0.881 & 0.901
        & 0.627 & 0.800 & 0.703 & 0.850
        & 0.734 \\
        Human\_mask
        & \textbf{0.594} & \textbf{0.820} & \textbf{0.689} & \textbf{0.874}
        & \textbf{0.847} & \textbf{0.649} & \textbf{0.735} & \textbf{0.823}
        & \textbf{0.925} & \textbf{0.874} & \textbf{0.899} & \textbf{0.915}
        & \textbf{0.709} & \textbf{0.862} & \textbf{0.778} & \textbf{0.891}
        & \textbf{0.775} \\
        \bottomrule
    \end{tabular}%
    }
\end{table*}

\noindent\textbf{Clinical efficacy.}
Beyond linguistic similarity, we evaluate clinical finding consistency across four categories: primary lesions, lymph node involvement, bone metastases, and negative findings. As reported in Table~\ref{tab:lesion_repr_ce}, LesionRG achieves a macro F1 of 0.791, substantially outperforming UniPSMA (0.323) and PET2Rep (0.255). In particular, LesionRG achieves F1 scores of 0.832, 0.774, 0.845, and 0.712 across the four categories, respectively, consistently surpassing both baselines. Although PET2Rep achieves high recall for lymph node (0.987) and bone metastasis (0.974) findings, its substantially lower precision indicates a tendency toward positive predictions. In contrast, LesionRG maintains a more balanced precision-recall trade-off while achieving the highest accuracy across all four categories. These improvements demonstrate that LesionRG enhances not only report-level similarity but also the consistency of clinically relevant findings. Qualitative comparisons in Fig.~\ref{fig:qualitative_results} further illustrate that LesionRG preserves lesion-specific quantitative measurements, including SUVmax values for mediastinal lymph node and osseous lesions, while competing methods frequently omit or misrepresent the corresponding findings. 

To further validate lesion-level image-text alignment, we conduct bidirectional cross-modal retrieval over 2,025 lesion-caption pairs, achieving Recall@5 of 50.27\% and 50.42\% for image-to-text and text-to-image retrieval, respectively. Detailed retrieval and qualitative lesion-caption results are provided in Supplementary Material Sec.~\ref{sec:exp_lesion}.

\subsection{Cross-Tracer Adaptation to FDG PET/CT}
\label{sec:exp_fdg}

To evaluate the generalizability of our framework across PET tracers, we adapt the PSMA-pretrained model to FDG PET/CT report generation through fine-tuning on the public AutoPET-RG-Lym report dataset~\cite{jiao2025petrg, dexl_autopet3_2026}. Lesion masks are obtained using LION, an FDG PET/CT segmentation model~\cite{pires2026lion}. We compare LesionRG against PET2Rep~\cite{zhang2026pet2rep} and PETRG-3D~\cite{jiao2025petrg} using both standard NLP metrics and PET-specific clinical evaluation metrics. As shown in Table~\ref{tab:fdg_transfer}, LesionRG consistently outperforms both baselines across all evaluated metrics. Compared with PETRG-3D, the strongest baseline, LesionRG improves METEOR from 0.268 to 0.325, ROUGE-L from 0.379 to 0.545, and BERTScore from 0.874 to 0.918, while achieving a substantial improvement in CIDEr (0.0024 to 0.0178). More importantly, the PET-specific clinical scores improve from 33.42 to 42.03 for PET-all and from 23.19 to 31.72 for PET-abn, indicating improved consistency in clinically relevant findings. These results demonstrate that lesion-centric representations learned from PSMA PET/CT can be effectively adapted to FDG PET/CT imaging, supporting the generalizability of LesionRG across different PET tracers. Qualitative results are shown in Supplementary Material Sec.~\ref{sec:exp_autopet_vis}.

\subsection{Ablation Study on Each Component}
\label{sec:exp_ablation}

We conduct an ablation study to evaluate the contributions of lesion-specific representations, hierarchical lesion-set fusion, and clinical reward-based post-training. Table~\ref{tab:ablation} summarizes their effects on both linguistic quality and clinical efficacy. Incorporating the lesion branch improves report generation, increasing BLEU-1 from 0.4125 to 0.4204, CIDEr from 0.0270 to 0.0860, and ROUGE-L from 0.2613 to 0.3318. More importantly, clinical Macro F1 increases substantially from 0.3175 to 0.7718, highlighting the importance of explicit lesion-level evidence for clinically consistent reporting. Introducing the lesion-set fusion module further improves BLEU-1 from 0.4204 to 0.4358 and clinical Macro F1 from 0.7718 to 0.7850, despite a slight decrease in CIDEr, suggesting that modeling inter-lesion relationships provides complementary benefits beyond individual lesion representations. Clinical reward-based post-training further improves all five NLP metrics, particularly CIDEr (0.0758 to 0.1189), while increasing clinical Macro F1 from 0.7850 to 0.7907. Overall, the complete framework achieves the highest performance across all evaluated metrics, demonstrating the complementary contributions of lesion-level grounding, inter-lesion aggregation, and clinical reward optimization.

\subsection{Sensitivity to Lesion Mask Source}
\label{sec:exp_masks}

We evaluate the robustness of LesionRG to lesion segmentation quality using a subset of 294 test cases, each independently annotated by clinical experts. For each case, we compare expert-annotated lesion masks with automatically predicted masks from a pretrained nnUNet model, while keeping the downstream report-generation pipeline unchanged. As shown in Table~\ref{tab:mask_source}, expert annotations achieve a clinical Macro F1 of 0.775, compared with 0.734 using automatically predicted masks. The performance differences are relatively small for primary lesions (0.689 vs. 0.667), lymph node involvement (0.735 vs. 0.684), and bone metastases (0.899 vs. 0.881), with a larger gap observed for negative findings (0.778 vs. 0.703). Despite the modest performance reduction, automatically predicted masks maintain strong clinical consistency across all categories, demonstrating the robustness of LesionRG to segmentation imperfections and its potential for fully automated PET/CT report generation.

%% file: sec/5_discussion.tex
\section{Discussion and Limitations}
\label{sec:discussion}
The results highlight the performance gain of incorporating explicit lesion-level evidence into PET/CT report generation. This gain suggests that lesion-specific visual features and measured SUVmax values complement whole-body representations. Qualitative comparisons also illustrate improved preservation of lesion-specific uptake measurements, highlighting the potential of explicit quantitative grounding.  After fine-tuning on FDG PET/CT data, LesionRG outperforms existing FDG report-generation baselines across both NLP and PET-specific clinical metrics. These results support extending the framework beyond PSMA imaging through tracer-specific adaptation.

Despite these improvements, several limitations remain. First, missed or inaccurate segmentation masks can reduce the completeness and accuracy of lesion-level evidence supplied to the model. Although our paired evaluation demonstrates relatively consistent performance using automatically predicted and expert-annotated masks, segmentation errors remain a potential source of reporting inaccuracies. Second, retaining individual lesion tokens alongside lesion-set summaries increases decoder input length as lesion count grows, raising computational costs in cases with numerous lesions. Third, while qualitative examples demonstrate the preservation of SUVmax measurements, systematic evaluation of numerical accuracy and lesion-to-measurement correspondence remains necessary. Finally, cross-tracer evaluation is limited to FDG-specific fine-tuning. Broader generalizability requires validation across independent cohorts, imaging protocols, and additional radiotracers.

%% file: sec/6_conclusion.tex
\section{Conclusion}
\label{sec:conclusion}

We present LesionRG, a lesion-grounded VLM for automated PET/CT report generation that integrates whole-volume context, lesion-specific visual representations, and explicit quantitative measurements. A hierarchical Set Transformer aggregates information across lesions, while clinical reward-based post-training further improves report consistency. Experiments on PSMA PET/CT show improvements over existing methods in both linguistic quality and clinical efficacy, with ablation studies validating the contributions of individual components. Furthermore, adaptation to FDG PET/CT demonstrates the potential of the proposed framework for cross-tracer report generation. These findings establish lesion-centric modeling and quantitative grounding as promising directions for clinically meaningful PET/CT report generation.

%% file: sec/X_suppl.tex
\clearpage
\setcounter{page}{1}
\maketitlesupplementary
\section{Supplementary Materials}
\subsection{Training protocol.}
\label{sec:exp_training}
\begin{figure}[t]
    \centering
    \includegraphics[width=0.85\columnwidth]{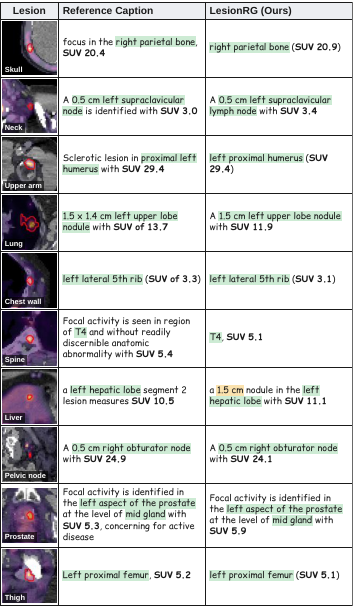}
    \caption{Qualitative lesion-captioning results on PSMA PET/CT test lesions with a frozen lesion encoder and no lesion measurements as input. Left: axial PET/CT fusion centered on the target lesion (red outline). Right: reference and generated captions. Green: concordant; yellow: additional or discrepant.}
    \label{fig:lesion_caption}
\end{figure}
\begin{figure*}[t]
    \centering
    \includegraphics[width=0.85\textwidth]{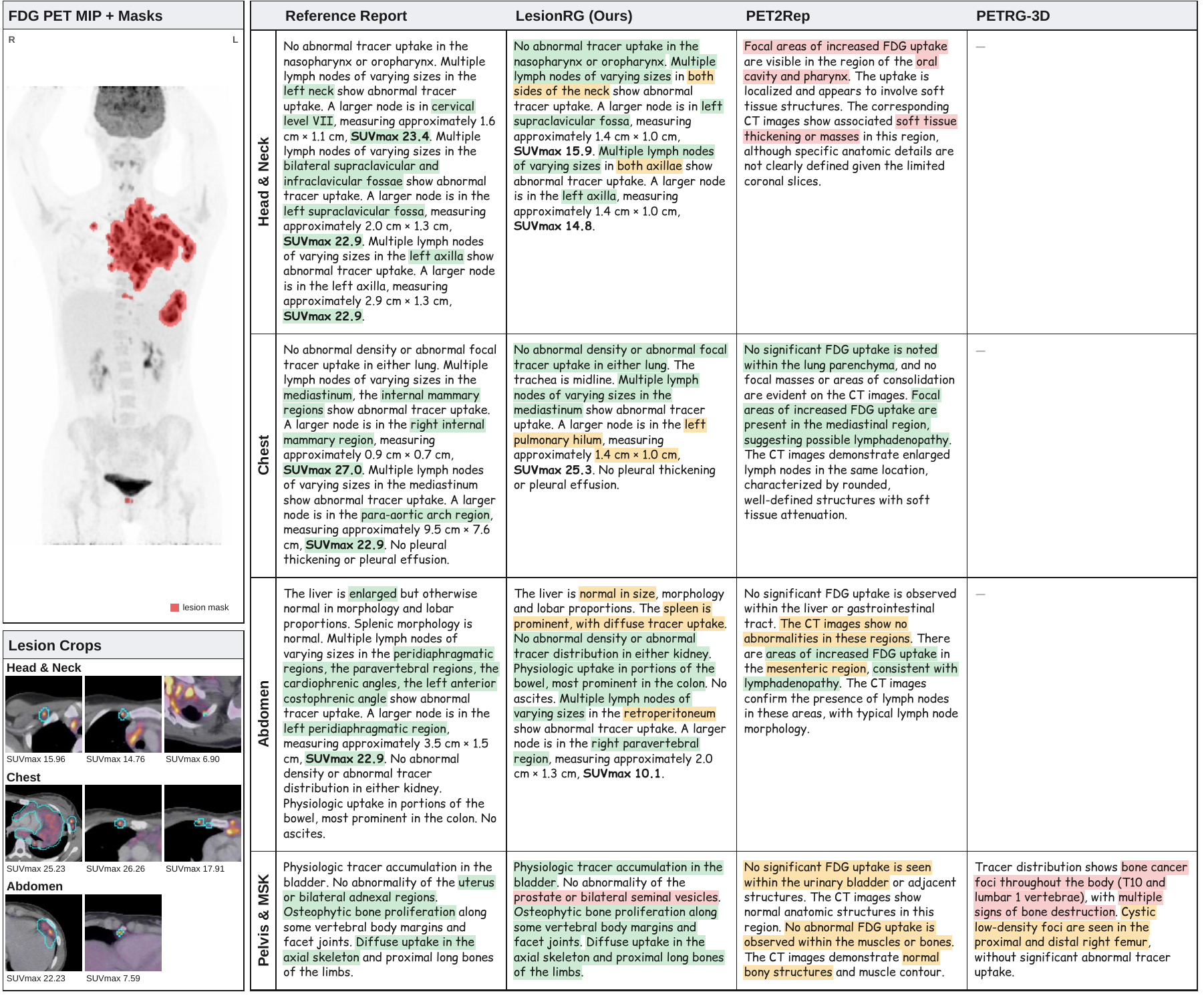}
    \caption{Qualitative comparison on a FDG PET/CT test case. Left: PET MIP with lesion masks (red) and selected lesion crops with measured $\mathrm{SUV}_{\max}$. Right: Reference and generated reports by region. Green: concordant; yellow: additional or discrepant; red: major discrepancy.}
    \label{fig:qualitative_results_fdg}
\end{figure*}
We first optimize lesion image-text alignment for 200 epochs with AdamW
($10^{-4}$ learning rate, batch size 32), selecting the checkpoint by
mean bidirectional validation Recall@1. The selected lesion encoder is
then frozen during lesion caption adaptation, which trains the token
projector and decoder LoRA for up to 20 epochs. Report supervision updates
the global and lesion projectors, decoder LoRA, and lesion-boundary
embeddings, while keeping both vision encoders and the base decoder frozen.
The global-plus-lesion baseline is trained for 20 epochs, and the
caption-initialized set-fusion model is trained for 15 epochs. Report
training uses four GPUs, an effective batch size of 32 cases, AdamW, and
learning rates of $10^{-4}$ for projectors/fusion and $2\times10^{-5}$ for
LoRA/boundary embeddings. Checkpoints are selected using validation
report loss. The selected lesion-contrastive, lesion-caption,
baseline-report, and $P=4,K=8$ fusion checkpoints correspond to epochs
149, 5, 7, and 7, respectively. The best set-fusion checkpoint initializes
reinforcement-learning post-training, during which only decoder LoRA is
updated for two epochs. The default post-training configuration samples
four reports per case, uses 24 cases per global update, and applies a
$10^{-6}$ learning rate and a KL coefficient of 0.01. Unless otherwise
specified, generation uses greedy decoding with a maximum of 2,048 new
tokens.

\subsection{Lesion Representation and Grounding Analysis}
\label{sec:exp_lesion}

To assess the effectiveness of lesion-level image-text alignment, we evaluate the trained lesion encoder through bidirectional cross-modal retrieval between lesion-centered PET/CT inputs and their corresponding clinical descriptions. Retrieval is performed over a shared test pool of 2,025 lesion-caption pairs, with random retrieval serving as a reference baseline.

As shown in Table~\ref{tab:lesion_repr}, our lesion encoder achieves Recall@1, Recall@5, and Recall@10 of 18.37\%, 50.27\%, and 63.26\% for image-to-text retrieval, respectively. Comparable performance is observed in the reverse direction, reaching 19.60\%, 50.42\%, and 63.85\%. Both directions substantially outperform random retrieval, which yields only 0.05\%, 0.25\%, and 0.49\% at the corresponding ranks. Notably, approximately half of the queries retrieve their corresponding matches within the top five candidates, despite the large retrieval pool and potentially similar descriptions across lesions. These results demonstrate effective cross-modal alignment at the individual lesion level, supporting the use of lesion-specific representations for downstream report generation.

To further evaluate the representational capability of the lesion encoder, we freeze it and fine-tune a projector and an LLM for lesion captioning. Qualitative results are shown in Fig.~\ref{fig:lesion_caption}. Across diverse sites, including bone, lymph node, lung, liver and prostate lesions, the generated captions consistently identify the correct anatomical location at fine granularity, such as the vertebral level, the rib, and the nodal station. They also reproduce the reported lesion size when it is available. However, without explicit lesion measurements, SUVmax values are only approximated from the encoded PET features. Most generated values fall close to the reference, but they are rarely exact and deviate by up to 1.8 (e.g., 11.9 vs. 13.7 for the lung nodule). The captions also occasionally omit qualitative descriptors, such as the sclerotic appearance of the humeral lesion, or add details absent from the reference, such as an unreported lesion size. These observations suggest that the lesion encoder captures rich anatomical information, while precise quantitative values are better supplied through explicit measurement grounding. This motivates the measurement-aware design of our report-generation framework.

\begin{table}[t]
    \centering
    \caption{Bidirectional lesion-level image-text retrieval
    on 2,025 lesion-caption pairs, reported as Recall@$K$ (\%).
    Random retrieval provides the chance-level reference
    (identical in either direction).}
    \label{tab:lesion_repr}
    \small
    \setlength{\tabcolsep}{6pt}
    \begin{tabular}{lccc}
        \toprule
        Direction & R@1 & R@5 & R@10 \\
        \midrule
        Image $\rightarrow$ Text & 18.37 & 50.27 & 63.26 \\
        Text $\rightarrow$ Image & \textbf{19.60} & \textbf{50.42} & \textbf{63.85} \\
        \midrule
        Random & 0.05 & 0.25 & 0.49 \\
        \bottomrule
    \end{tabular}
\end{table}

\subsection{Qualitative Results on AutoPET-FDG dataset}
\label{sec:exp_autopet_vis}
Qualitative results for AutoPET-FDG is shown in Fig~\ref{fig:qualitative_results_fdg}. Lesion crops are derived from LION model outputs. Our method captures the multi-station distribution described in the reference report, including cervical, supraclavicular, axillary, mediastinal and abdominal lymph node involvement, and it correctly reports the absence of pulmonary abnormalities. The baselines show more serious failures. PET2Rep reports abnormal uptake in the oral cavity and pharynx, which the reference explicitly describes as normal. It also reports mesenteric lymphadenopathy, and it gives no lesion-level measurements. PETRG-3D describes only skeletal findings, including vertebral metastases with bone destruction that are absent from the reference, and it omits the nodal disease entirely. Together, these results indicate that lesion-level grounding transfers to FDG imaging and helps keep the generated findings and measurements tied to the segmented disease.